\documentclass[runningheads]{llncs}
\usepackage[T1]{fontenc}    
\usepackage{graphicx}
\usepackage{hyperref}
\usepackage{color}

\usepackage{multirow}
\usepackage{amsmath,amssymb,amsfonts}
\usepackage{cite}
\usepackage[most]{tcolorbox}
\usepackage[inline]{enumitem}
\usepackage{booktabs}
\usepackage[table]{xcolor}
\usepackage{subcaption}
\usepackage[para]{footmisc}

\newtcolorbox{rqanswer}{
    enhanced,
    colback=gray!20,
}

\begin{document}

\title{Search-Based Context Engineering for AI Agents: Optimizing Token Usage and Task Performance}
\titlerunning{Search-Based Context Engineering for AI Agents}
\authorrunning{Geiger et al.}

\author{Alina Geiger\inst{1} \and
Lukas Twist\inst{2} \and
Giusy Annunziata\inst{3}\and
Ruizhen Gu\inst{4} \and
Franz Rothlauf\inst{1} \and
Dominik Sobania\inst{5}}
\institute{Johannes Gutenberg University Mainz, Germany
\email{\{geiger,rothlauf\}@uni-mainz.de}
\and 
King's College London, United Kingdom
\email{lukas.twist@kcl.ac.uk}
\and 
University of Salerno, Italy
\email{gannunziata@unisa.it} 
\and 
Independent Researcher, United Kingdom
\email{ravenna1031@gmail.com}
\and
paluno – the Ruhr Institute for Software Technology, University of Duisburg-Essen, Germany
\email{dominik.sobania@uni-due.de}
}

\maketitle

\begin{abstract}
LLM-based agents rely on tools to retrieve the information needed to solve complex tasks. However, every retrieved token enlarges the context, increasing cost and energy consumption. Context engineering addresses this trade-off, yet its design space is too large to explore manually, and existing search-based approaches optimize only isolated aspects of an agent rather than its entire context. 
To fill this gap, we approach context engineering as a multi-objective search problem and use NSGA-II with accuracy and token usage as objectives to simultaneously optimize an agent's system prompt, its tool-call budget, and the parameters controlling how much content its tools return.  
We evaluate our approach with two open-weight LLMs on fact verification and question-answering benchmarks against the baseline configuration. 
On fact verification, NSGA-II finds configurations that reduce token usage by $8\%$--$27\%$ without any significant loss in accuracy. On question answering, token usage is reduced by up to $23\%$, and in most cases NSGA-II again finds configurations that reduce token usage without sacrificing accuracy.
These results show that search-based optimization is an effective approach to design agents that are both accurate and efficient.
\end{abstract}

\section{Introduction}
In recent years, Large Language Models (LLMs) have been widely adopted for everyday tasks. LLM-based agents extend these models with tools, such as web search, code execution, or external APIs, to address more complex, multi-step problems~\cite{schick2023toolformer,qin2024toolllm,shen2023hugginggpt}. Practical examples range from resolving issues in software repositories~\cite{jimenez2024swe} to question answering agents that require information from additional knowledge sources~\cite{yao2023reactsynergizingreasoningacting}. Since an agent's weights are fixed at inference time, much of its behavior depends on the context it receives, i.e., the system prompt, the given tool descriptions, the results returned by the tools, as well as the complete interaction history. 

Recent work found that tool usage can substantially increase an agent's performance~\cite{schick2023toolformer,yao2023reactsynergizingreasoningacting}. However, each tool call adds its results to the context, and as the full  history is passed to the model in every step, the token usage increases dramatically, which increases cost and energy consumption. Moreover, an agent's performance can degrade when the context is too long, noisy, or poorly structured~\cite{liu2024lost,shi2023large}. Conversely, if the provided context is not sufficient, key information could be missing, preventing the agent from giving accurate answers~\cite{joren2025sufficient}. Therefore, handling this trade-off is central in designing accurate and efficient agents.

Context engineering addresses this challenge by systematically managing what enters the model's context window~\cite{mei2025survey}. Harness engineering, which is a closely related concept, addresses the software around the model, such as the supported tools and their configuration \cite{young2025harnesses}. Both introduce a large search space that is difficult to optimize manually. Prior work has explored search-based optimization of prompts~\cite{bussing2026mo,sinha2024survival,fernando2024promptbreeder} or of configurations concerning an agent's runtime~\cite{gong2025ga4gc}, but not its entire context.

Consequently, this work formulates context engineering as a multi-objective search problem. Instead of tuning an agent by hand, we simultaneously optimize its system prompt, its tool-call budget, and the parameters that control how much content its tools return. The result is not a single configuration but a set of Pareto-optimal trade-offs between task performance and token usage, from which practitioners can choose the configuration that best fits their cost and accuracy requirements.

In particular, we optimize a ReAct-style agent~\cite{yao2023reactsynergizingreasoningacting} that answers questions and verifies claims by using tools with access to Wikipedia's API. The search-space covers the system prompt, the maximum number of tool calls, and all tool parameters that control what content is retrieved, as these parameters directly influence the context length. For example, when the agent searches for a keyword on a Wikipedia page, the tool could return only the sentences containing the keyword, a fixed number of following sentences, the surrounding section, or the entire article. Returning less content saves tokens but risks omitting information the agent needs.

We evaluate our approach on four established datasets from the two task domains question answering and fact verification, using two open-weight LLMs from different model families. As multi-objective search-based method, we use NSGA-II~\cite{deb2002fast} with accuracy and token usage as objectives. As baselines, we test the agents without access to any tools and with tool access and a standard configuration taken from literature~\cite{yao2023reactsynergizingreasoningacting}.

We find that the use of NSGA-II significantly reduces token usage of the agent while keeping a similar task performance for almost all benchmark problems and analyzed LLMs. For fact verification, this reduction comes without any loss in accuracy and is up to $27\%$. For question answering, we find in 3 out of 4 cases configurations with a token usage reduction between $5\%$--$23\%$ and similar performance compared to the baseline. 
Our results highlight the high potential of search-based optimization methods for the design of efficient and accurate agents. 

Section~\ref{sec:rel_work} discusses related work. Section~\ref{sec:method} describes our agentic system. In Section~\ref{sec:problems} the benchmark problems are described, followed by the experimental setup in Section~\ref{sec:experimental_setup}. The results are presented and discussed in Section~\ref{sec:result}. Section~\ref{sec:conclusion} concludes this work. 

\section{Related Work}\label{sec:rel_work}
In genetic improvement, search-based methods are used to optimize functional and non-functional properties of software, e.g., energy consumption or runtime~\cite{petke2017genetic,brownlee2023enhancing}. Recently, LLM-based agents~\cite{schick2023toolformer,yao2023reactsynergizingreasoningacting} are increasingly applied to tasks across many domains~\cite{wang2024survey}. Likewise, these agents have configurations that influence their performance and their non-functional properties such as token costs~\cite{kapoor2025ai}. At inference time, especially the context of an agent influences its behavior~\cite{mei2025survey} and thus offers significant potential for multi-objective optimization. However, prior work usually optimizes only specific parts of an agent's context. For example, several studies optimize only prompts to improve performance and lower cost~\cite{bussing2026mo} or increase security~\cite{sinha2024survival}. Kapoor et al.~\cite{kapoor2025ai} optimize accuracy and cost of an agent by tuning the temperature of LLM modules, the few-shot examples, and whether to add formatting instructions. SkillMOO~\cite{gong2026skillmoo} optimizes skill bundles that enter an agent's context taking into account performance and cost. Barker et al.~\cite{barker2025faster} optimize the parameters of a RAG pipeline, such as the number and size of chunks, in a multi-objective manner. 
Closest to our work, GA4GC~\cite{gong2025ga4gc} optimizes runtime and performance of an agent, considering the hyperparameters of the agent's LLM, prompt templates, the number of tool calls, as well as timeout and cost constraints. However, none of these works consider the content a tool returns into an agent's context as a tuneable parameter. 

Furthermore, current context-management literature mainly focuses on compressing context~\cite{xu2024recomp,jiang2023llmlingua}, masking or folding past tool observations~\cite{lindenbauer2025complexity,ye2025agentfold}, or managing when tool descriptions enter an agent's context~\cite{zhang2025ecoact}. However, they do not consider the configuration of the tools itself as tuneable parameters. We suggest approaching context engineering as a multi-objective search problem that includes the tool configurations, with performance and token usage as objectives.

\section{Agentic System}\label{sec:method}

We optimize an agent's context by searching for an agent configuration where the provided context contains sufficient information for effective task completion while using as few tokens as possible. To achieve this, we perform a multi-objective optimization over the agent's system prompt, tool-call budget, and the parameters of its retrieval tools. We adopt the agent design of  ReAct~\cite{yao2023reactsynergizingreasoningacting}, in which an LLM calls Wikipedia tools to answer questions or to verify claims.

\begin{figure}[t]
    \centering
    \includegraphics[width=1.0\linewidth]{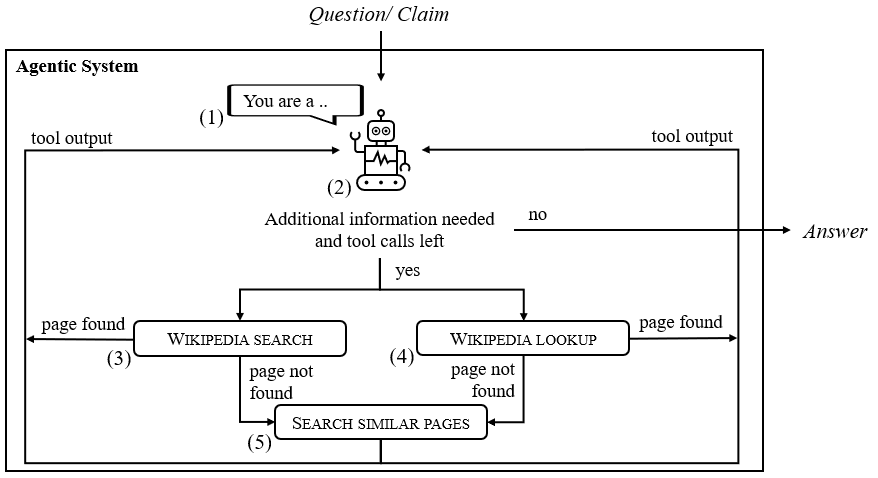}
    \caption{Overview of the agent system. Given a question and a system prompt (1), the LLM (2) decides whether to answer immediately or to request more information via tool calls if the tool call budget is not exceeded yet. The tools \textsc{Wikipedia Search} (3) or \textsc{Wikipedia Lookup} (4) return information according to their configuration back to the LLM if the target page is found. If a page is not found, \textsc{Search Similar Pages} (5) is called, returning either a list of similar pages or a message that none were found.}
    \label{fig:agentic_system}
\end{figure}

Fig.~\ref{fig:agentic_system} gives an overview of the agent that is later optimized to solve question-answering or fact verification tasks. An LLM receives a system prompt and a question and decides if it needs additional information to answer the question. If this is the case, the agent can call two tools: \textsc{Wikipedia search} and/or \textsc{Wikipedia lookup}. 

\textsc{Wikipedia Search} searches for a Wikipedia page by title and, if found, returns the first $n$ sentences of the page and optionally the section headings. If the page is not found, it searches for $k$ similar pages using the search option of the Wikipedia API. 
\textsc{Wikipedia lookup} searches for a keyword on a Wikipedia page and returns depending on the configuration the whole article, a section defined by the keyword, all sentences containing that keyword or the $m$ sentences following the first keyword match (including the sentence containing the keyword match). If the looked up page does not exist, $k$ similar pages are returned. 

Agents can call tools up to $t$ times or respond if they expect to know the answer. After reaching the maximum number of tool calls, the agent is asked to respond immediately. 

The performance of an agent is measured in terms of accuracy and average token usage. Accuracy is defined as the fraction of questions answered correctly. We measure the average token usage over $N$ questions as 

\begin{equation}
\label{eq:token_usage}
\mathrm{average\_token\_usage}
=
\frac{1}{N}
\sum_{i=1}^{N}
\left(
0.25 \cdot \mathrm{input\_tokens}_i
+
\mathrm{output\_tokens}_i
\right)
\end{equation}

taking into account that output tokens are more costly than input tokens~\cite{bussing2026mo}. The input tokens are the system prompt, the tool descriptions, the user prompt including the question and the format instruction, and the tool results. The output tokens are the tool calls, the thinking part, and the final output. For each turn, the history (including all prior inputs and outputs) is re-sent, therefore, the input tokens grow with each tool call. Both accuracy and weighted token usage are used as objectives during optimization.

\section{Problem Domains}\label{sec:problems}

Following Yao et al.~\cite{yao2023reactsynergizingreasoningacting}, we consider two
knowledge-intensive problem domains, question answering and fact verification, using the same datasets (\textsc{HotpotQA} and \textsc{FEVER}). For each of the two domains, we add an additional more recent dataset (\textsc{MuSiQue} and \textsc{CREAK}). All datasets are retrieved from Hugging Face.~\footnote{https://huggingface.co/} 

\paragraph{Question-Answering}
\textsc{HotpotQA}~\cite{yang2018hotpotqa} is a question-answering dataset that requires information retrieval over multiple Wikipedia articles to correctly answer the questions. The questions are categorized into three difficulty levels: easy, medium, and hard.
\textsc{MuSiQue}~\cite{trivedi2022musique} is similar to \textsc{HotpotQA} but its questions require two to four connected reasoning steps to arrive at the correct answer, while \textsc{HotpotQA} questions only require one or two steps.\footnote{Note that a single reasoning step may require several tool calls.} We use the number of reasoning steps as difficulty level. Only answerable questions are included.

\paragraph{Fact Verification}

\textsc{FEVER}~\cite{thorne2018fever} is a fact verification dataset that consists of claims that can be verified against information from Wikipedia. We use a version of \textsc{FEVER} included in the benchmark KILT~\cite{petroni2021kilt} that only considers claims that are supported or refuted based on Wikipedia pages. 
\textsc{CREAK}~\cite{onoe2021creak} is a fact checking dataset that requires entity knowledge and commonsense reasoning to verify the given claims, which are based on Wikipedia. 

We sample from each dataset 240 questions/claims for training and 240 different ones for testing. All dataset categories are equally balanced. The same questions are used across runs. 

\section{Experimental Setup}\label{sec:experimental_setup}

\paragraph{Agentic System} We implement the agent using Pydantic AI. As the agent's LLMs, we choose \textsc{gemma-4} (31B parameters) and \textsc{gpt-oss} (20B parameters), both served through Ollama's cloud API. We focus on small, open-weight models capable of tool calling, since they are cost-efficient and offer advantages regarding privacy and transparency in contrast to closed models~\cite{wolfe2024laboratory}. To cover both a reasoning and non-reasoning model, we run \textsc{gemma-4} in non-reasoning mode and \textsc{gpt-oss} in low-reasoning mode. The Wikipedia tools retrieve content from live Wikipedia pages, which are accessed via its API.  

\begin{figure}[t]
    \centering
    \includegraphics[width=1.0\linewidth]{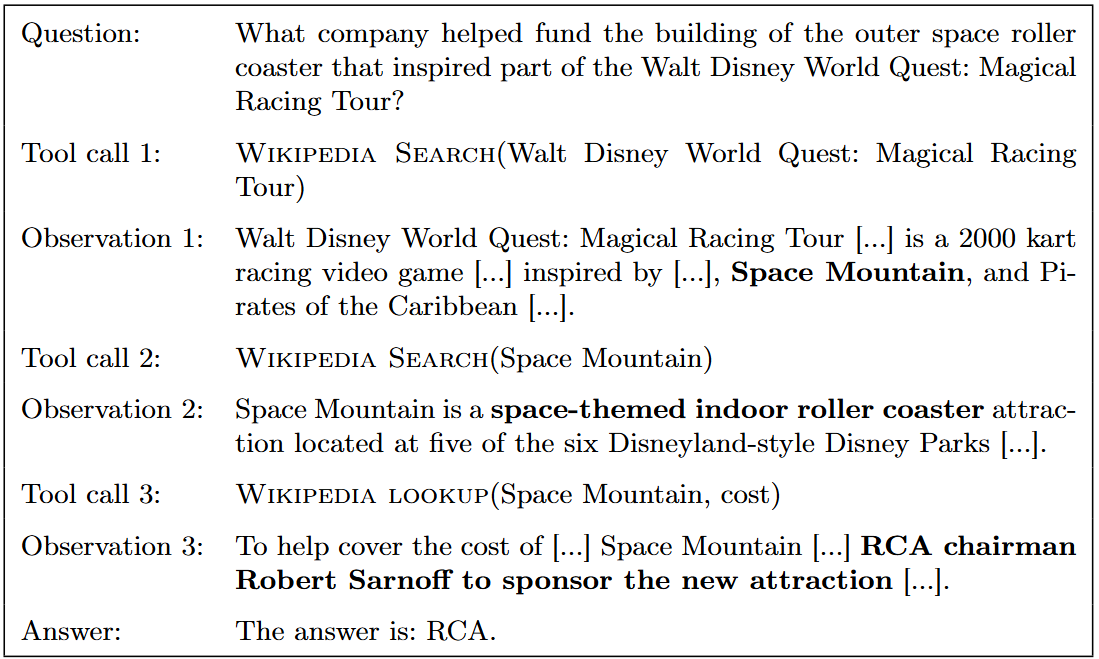}
    \caption{Example added to the system prompt for the \textsc{HotpotQA} dataset. The agent is asked a question and can answer it using the tools \textsc{Wikipedia search} and \textsc{Wikipedia lookup}.}
    \label{fig:prompt_example}
\end{figure}

\paragraph{System prompt}
The agent's LLM receives a system prompt that we optimize as a parameter. We define $4$ system prompts that vary in their emphasis on accuracy versus efficiency, as well as in their instructions for tool use. The baseline system prompt is shown in Fig.~\ref{fig:system_prompt1}. The description of the tools changes depending on the parameter configuration. 
For each dataset, a problem-specific example is added that shows how the agent can use the tools \textsc{Wikipedia Search} and \textsc{Wikipedia lookup}. The prompt example for the \textsc{HotpotQA} dataset is shown in Fig.~\ref{fig:prompt_example}. All questions taken as prompt examples are excluded from the training and test set used in further experiments.

For the baseline runs without tool access, the list of available tools and the example is replaced with the sentence \textit{No tools are available. Answer from your own knowledge only}.
For each question or claim given to the agent, a format instruction is added. For example, the format instruction for \textsc{HotpotQA} is \textit{Answer with a short factual answer only. End your response with 'The answer is: <your answer>'.} 

\begin{figure}[]
\lstset{
  frame=lines,
  basicstyle=\small,
  moredelim=[is][\textbf]{_}{_}
}
    \centering
    \caption{Standard system prompt of the agent when tools are available.}
    \label{fig:system_prompt1}
    \begin{lstlisting}
    "You are a question-answering assistant. Answer the user's 
    question as accurately as you can. Available tools: 
    <TOOL DESCRIPTION>. You have a maximum of <t> tool calls. 
    Here is an example of how to use the tools: <EXAMPLE>" 
\end{lstlisting}
\end{figure}

\begin{table}
    \centering
    \begin{tabular}{l | p{6cm}}
    \toprule
    Parameter & Search Space \\
    \midrule
         System prompt profile & \{\textbf{1}, 2, 3, 4\} \\
         Max tool calls $t$ & \{2, 4, \textbf{6}, 8, 10, 12, 14, 16, 18, 20\} \\
         \textsc{Wikipedia Search} $n$ sentences & \{1, 3, \textbf{5}, 7, 9\} \\
         \textsc{Wikipedia Search} section headings & \{"on", \textbf{"off"}\} \\
         \textsc{Wikipedia Lookup} mode & \{\textbf{"next sentences"}, "full article", "section", "keyword sentences"\} \\
	       \textsc{Wikipedia Lookup} $m$ sentences & \{\textbf{1}, 3, 5, 7, 9\} \\
           $k$ similar pages & \{1, 3, \textbf{5}, 7, 9\} \\
           \bottomrule
    \end{tabular}
    \caption{Hyperparameter search space for the agent configuration. The baseline configuration is highlighted in bold.}
    \label{tab:hyperparameter_search_space}
\end{table}

\paragraph{Tool configurations}
Setting up an agent includes many design choices, from the agent's LLM, to its system prompt and the configuration of the tools it uses. These parameter settings directly influence the agent's context and, therefore, its token usage and accuracy. 
Table~\ref{tab:hyperparameter_search_space} shows the search space defined for each parameter in our experiments. For example, the number of tool calls $t$ can be set between $2$ and $20$ in steps of $2$, and the number of similar pages $k$ can vary between $1$ and $9$. 
For the baseline runs, we define a standard setting (highlighted in bold) similar to Yao et al.~\cite{yao2023reactsynergizingreasoningacting}.

\paragraph{Optimization}
NSGA-II~\cite{deb2002fast} is a multi-objective genetic algorithm that searches for a set of Pareto-optimal solutions. First, a population of candidate solutions is generated randomly, except for one individual using a standard configuration similar to the baseline.~\footnote{We used $t=10$ and $m=5$ to account for the more difficult \textsc{MuSiQue} dataset.} We set a population size of $8$. All configurations are evaluated on the training questions and the accuracy and average weighted token usage is measured. Afterwards, the individuals are ranked considering whether they are dominated by others or not. All individuals that are not dominated by any other individual are assigned to the first Pareto front. Then, the ones that were only dominated by the first front are assigned to the second front and so on. On each front the candidates are assigned a crowding distance as candidates are preferred that are in less crowded regions. The candidates with the highest accuracy or lowest token usage get an infinitely high crowding distance. 

The search process is performed for $6$ generations. In each generation, $8$ distinct offspring candidates are generated. We use tournament selection of size two with replacement. The winner of the tournament is the candidate with the higher ranking on the Pareto front or, in case of a tie, with the higher crowding distance. If there is again a tie, one is selected randomly. We use uniform crossover and mutate a randomly chosen parameter with probability $1/7$.

The offspring is evaluated and afterwards, the next generation is selected from the total set of parents and offspring by selecting the best candidates according to their rank and crowding distance. This is repeated every generation. The final result is the first Pareto front of the last generation. For a subsequent analysis, we pick from this Pareto front the most-accurate, the one in the middle~\footnote{If there is an even number of solutions on the Pareto front, we pick from the two solutions around the middle the more token-efficient one.}, and the most token-efficient solution and evaluate them on unseen test questions. 

\paragraph{Answer Evaluation}
For the fact verification datasets, we extract the text following "The answer is:" from the agent's final response (or the response's last line if this marker is absent), and check which label keyword (True or False, Supports or Refutes)  it contains. If a response contains both keywords or neither keyword, the answer is marked as incorrect.

For the question-answering datasets, a correct answer can be phrased in many ways, so string matching alone is unreliable. We first attempt an exact match after normalizing the extracted answer and the ground truth (lower-casing, stripping articles, and punctuation). If this does not match, we fall back to an LLM judge from the \textsc{DeepSeek-V4-Flash} series (temperature = $0.0$, reasoning disabled)~\footnote{The model got updated from \textsc{DeepSeek-V4-Flash} to \textsc{DeepSeek-V4.1-Flash} during our experiments. For consistency, we re-judged all answers on the test set with the newer model.}, which is with 763B parameters much larger compared to the agent LLMs. Given the question, the ground-truth, and the agent's answer, the judge is asked to decide whether they are semantically equivalent. The judge model is different from the models used for the agents so it never grades its own answers~\cite{panickssery2024llm}. To validate the LLM judge, we manually graded a random sample of 100 judge decisions from the test set. Overall, we agreed with the judge in 97\% of the cases.

In 0.03\% of the cases, the agent failed to provide an answer at all. Reasons are, e.g., the tool call limit is reached but the agent keeps trying to call tools, an agent runs into a timeout, or gets stuck in a repetition loop. In all of these cases, the questions are not considered for the subsequent analysis, meaning the accuracy and token usage are only calculated for the successful agent calls. 

\paragraph{Statistical Analysis}
We perform 5 runs per dataset for both baseline configurations and for NSGA-II. From the Pareto front of each NSGA-II run, we select three configurations based on the training results. We compare their test results with those of the baseline with tool usage for significant differences. We average correctness and token usage of each test question over the 5 runs and apply a paired bootstrap test ($\alpha = 0.05$)~\cite{koehn2004statistical,dror2018hitchhiker}. We apply a Bonferroni-Holm correction~\cite{holm1979simple} due to multiple comparisons.

\section{Results}\label{sec:result}

\begin{figure}[h]
    \centering
    \includegraphics[width=1.0\linewidth]{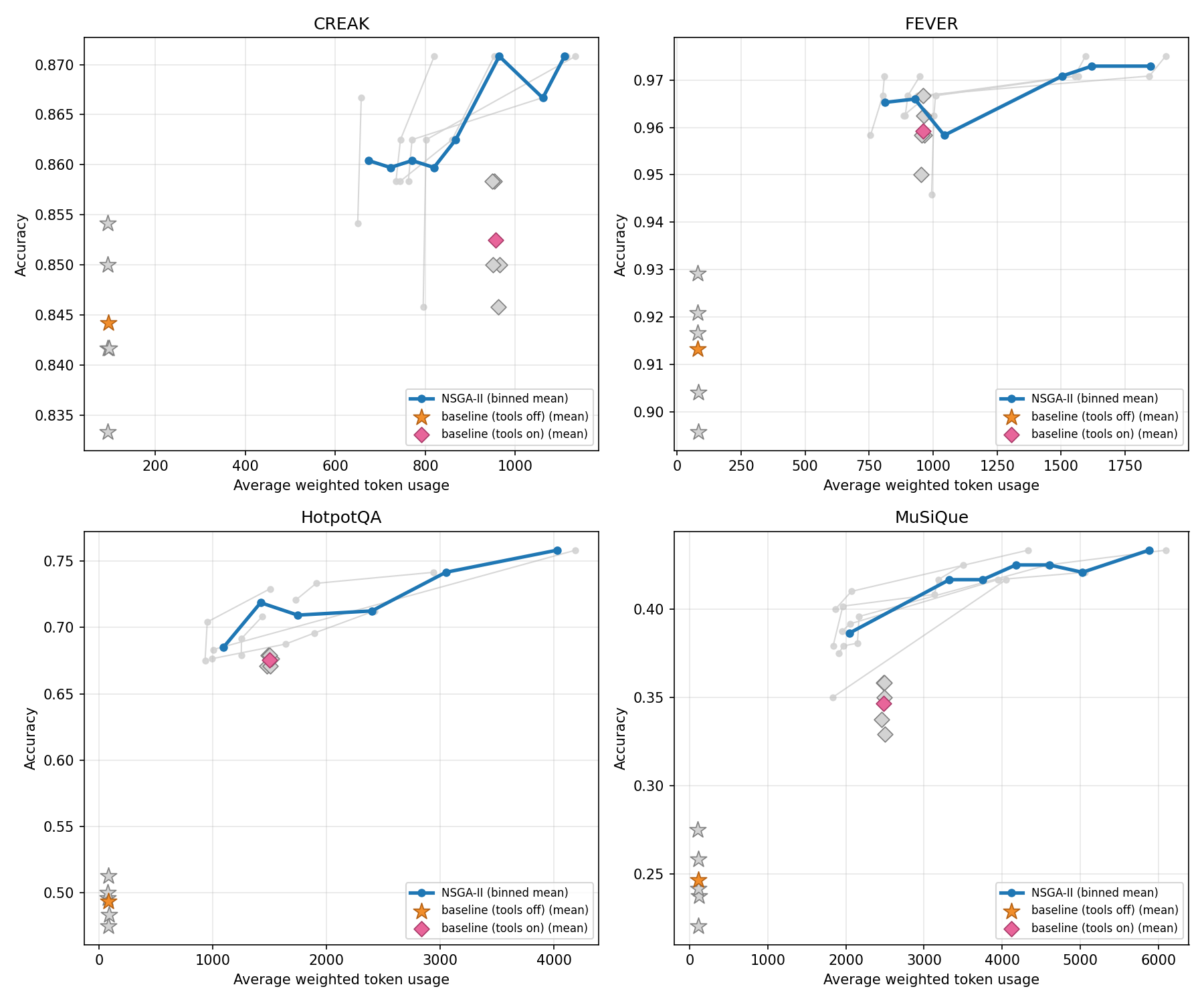}
    \caption{Accuracy and weighted token usage on the training set for each dataset. Grey lines show the final Pareto fronts of each NSGA-II run. The blue line indicates the mean accuracy of the Pareto-front configurations, averaged within 10 equally wide token bins. Grey stars and diamonds mark the baseline runs without and with tool usage. The corresponding colored markers show the mean over 5 runs. The results are generated using \textsc{gemma-4} as the agent's LLM.}
    \label{fig:train_results_gemma4}
\end{figure}

\newpage

\begin{figure}[t]
    \centering
    \includegraphics[width=1.0\linewidth]{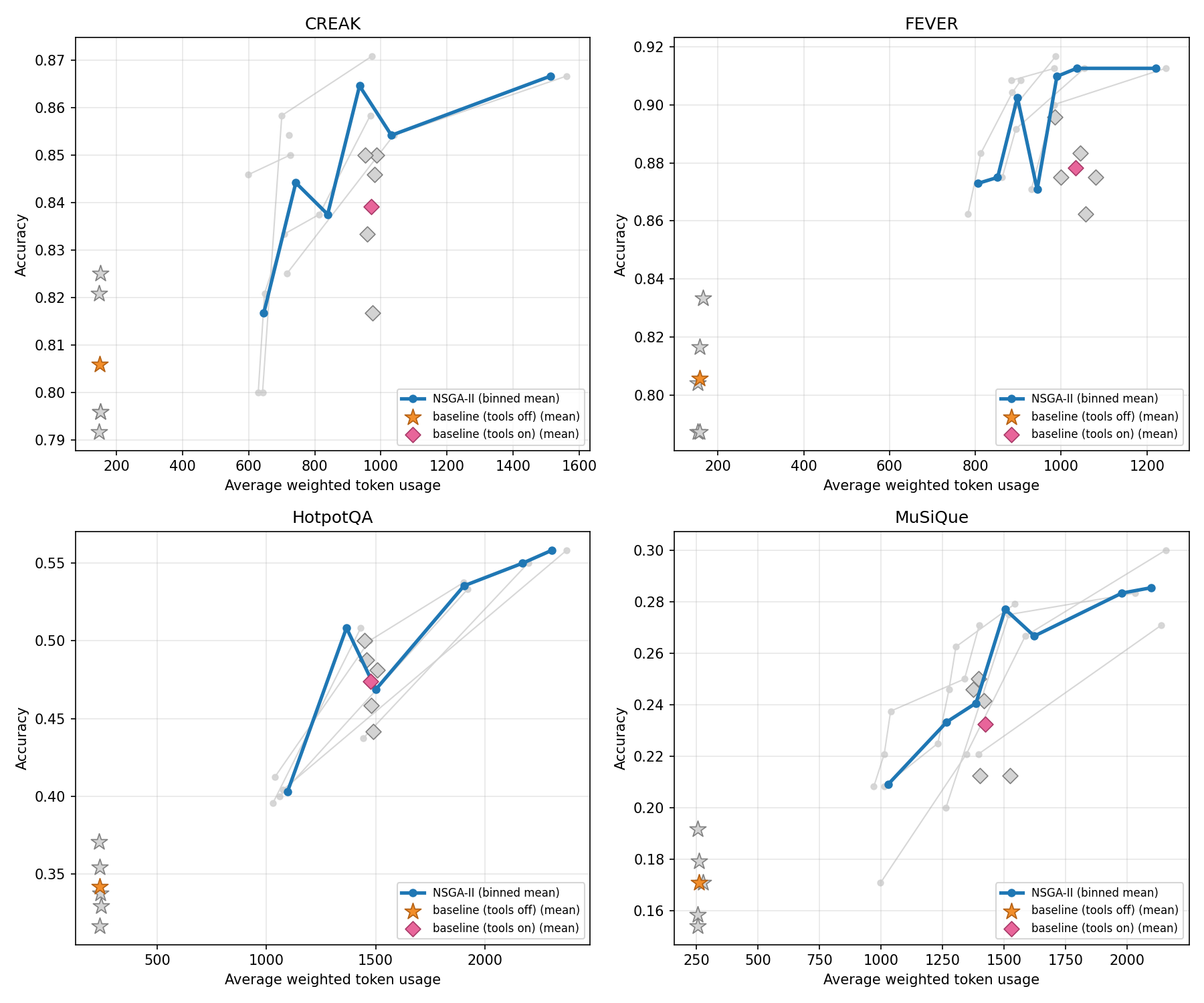}
    \caption{Accuracy and weighted token usage on the training set for each dataset. Grey lines show the final Pareto fronts of each NSGA-II run. The blue line indicates the mean accuracy of the Pareto-front configurations, averaged within 10 equally wide token bins. Grey stars and diamonds mark the baseline runs without and with tool usage. The corresponding colored markers show the mean over 5 runs. The results are generated using \textsc{gpt-oss} as the agent's LLM.}
    \label{fig:train_results_gpt_oss}
\end{figure}

We analyze the Pareto fronts found by NSGA-II during search.
Figure~\ref{fig:train_results_gemma4} shows results on the training set for \textsc{gemma-4} for the baseline without tools, the baseline with tools, and NSGA-II. For the baselines, a colored marker indicates the mean; for NSGA-II, a blue line shows the Pareto front averaged over 5 runs.

For the baselines, tool usage increases accuracy on all problems but, as expected, also substantially increases token usage. For example, on \textsc{MuSiQue}, accuracy increases by around $40\%$, while token usage increases more than 20 times compared to the baseline without tools.

On all problems, NSGA-II finds configurations that are either more accurate or more token-efficient. For the question-answering problems, the most accurate and the most token-efficient configuration differ substantially, so the Pareto fronts show a clear trade-off between accuracy and token usage. For the fact-verification problems, accuracy varies little along the front, so token usage can be reduced at almost no cost in accuracy.

Figure~\ref{fig:train_results_gpt_oss} shows the training results with \textsc{gpt-oss} as the agent's LLM. Overall, \textsc{gpt-oss} achieves a lower accuracy compared to \textsc{gemma-4}. Again, tool usage increases accuracy at the cost of higher token usage, and NSGA-II finds a set of Pareto-optimal solutions for all problems. Compared to \textsc{gemma-4}, however, these configurations differ more in accuracy and less in token usage.

\begin{table}[t]
\centering
\resizebox{\textwidth}{!}{%
\begin{tabular}{llrrrr}
\toprule
 &  & \multicolumn{2}{c}{\textsc{gemma-4-31b}} & \multicolumn{2}{c}{\textsc{gpt-oss-20b}} \\
\cmidrule(lr){3-4}\cmidrule(lr){5-6}
dataset & method & accuracy & weighted tokens & accuracy & weighted tokens \\
\midrule
\multirow{5}{*}{\textsc{CREAK}} & \textcolor{gray}{baseline (tools off)} & \textcolor{gray}{0.87} & \textcolor{gray}{91.72} & \textcolor{gray}{0.83} & \textcolor{gray}{143.97} \\
 & baseline (tools on) & \textbf{0.90} & 938.88 & 0.86 & 894.90 \\
 & NSGA-II (middle) & \textbf{0.90} & 752.03\rlap{$^{*}$} & 0.86 & 799.30\rlap{$^{*}$} \\
 & NSGA-II (most accurate) & 0.89 & 913.21 & 0.86 & 923.45 \\
 & NSGA-II (most token-efficient) & \textbf{0.90} & \textbf{725.81}\rlap{$^{*}$} & \textbf{0.87} & \textbf{651.18}\rlap{$^{*}$} \\
\midrule
\multirow{5}{*}{\textsc{FEVER}} & \textcolor{gray}{baseline (tools off)} & \textcolor{gray}{0.83} & \textcolor{gray}{92.98} & \textcolor{gray}{0.75} & \textcolor{gray}{167.77} \\
 & baseline (tools on) & \textbf{0.89} & 951.97 & 0.83 & 1043.83 \\
 & NSGA-II (middle) & \textbf{0.89} & 1055.25\rlap{$^{*}$} & 0.84 & 956.77\rlap{$^{*}$} \\
 & NSGA-II (most accurate) & \textbf{0.89} & 1288.08\rlap{$^{*}$} & \textbf{0.85} & 1018.88 \\
 & NSGA-II (most token-efficient) & \textbf{0.89} & \textbf{876.91}\rlap{$^{*}$} & 0.83 & \textbf{937.06}\rlap{$^{*}$} \\
\midrule
\multirow{5}{*}{\textsc{HotpotQA}} & \textcolor{gray}{baseline (tools off)} & \textcolor{gray}{0.46} & \textcolor{gray}{83.34} & \textcolor{gray}{0.35} & \textcolor{gray}{233.05} \\
 & baseline (tools on) & 0.71 & 1504.46 & \textbf{0.50} & 1464.36 \\
 & NSGA-II (middle) & 0.70 & 1397.25\rlap{$^{*}$} & 0.44\rlap{$^{*}$} & 1259.77\rlap{$^{*}$} \\
 & NSGA-II (most accurate) & \textbf{0.73} & 2490.84\rlap{$^{*}$} & \textbf{0.50} & 1959.92\rlap{$^{*}$} \\
 & NSGA-II (most token-efficient) & 0.69 & \textbf{1202.86}\rlap{$^{*}$} & 0.43\rlap{$^{*}$} & \textbf{1175.03}\rlap{$^{*}$} \\
\midrule
\multirow{5}{*}{\textsc{MuSiQue}} & \textcolor{gray}{baseline (tools off)} & \textcolor{gray}{0.18} & \textcolor{gray}{125.07} & \textcolor{gray}{0.16} & \textcolor{gray}{274.64} \\
 & baseline (tools on) & 0.28 & 2472.31 & \textbf{0.22} & 1374.11 \\
 & NSGA-II (middle) & 0.28 & 2262.32\rlap{$^{*}$} & \textbf{0.22} & 1310.56\rlap{$^{*}$} \\
 & NSGA-II (most accurate) & \textbf{0.32}\rlap{$^{*}$} & 4849.12\rlap{$^{*}$} & 0.21 & 1782.09\rlap{$^{*}$} \\
 & NSGA-II (most token-efficient) & 0.27 & \textbf{1892.58}\rlap{$^{*}$} & 0.19\rlap{$^{*}$} & \textbf{1157.39}\rlap{$^{*}$} \\
\bottomrule
\end{tabular}}
\caption{Accuracy and weighted token usage per dataset on the test set for \textsc{gemma-4-31b} and \textsc{gpt-oss-20b} as the agent's LLM. The mean over 5 runs is shown. The best results (with tool usage) per model are highlighted in bold. $^{*}$ marks NSGA-II results that differ significantly from the baseline (tools on).}
\label{tab:test_summary_all_models}
\end{table}

To analyze whether our results generalize to unseen data, we select three configurations from the training Pareto fronts with different trade-offs (most accurate, middle, and most token-efficient solution) and compare them to the baseline with tools on an unseen test set. Table~\ref{tab:test_summary_all_models} reports the mean accuracy and the mean weighted token usage on the test set for both models. 

For \textsc{gemma-4}, the most token-efficient solutions found by NSGA-II always significantly reduce token usage without a significant loss in accuracy. The token reduction is even up to $23\%$ compared to the baseline on \textsc{MuSiQue}. For the most accurate solution, we observe a significantly higher accuracy for the  \textsc{MuSiQue} dataset.
For the other datasets, the accuracy remains similar. 
For \textsc{gpt-oss}, the most token-efficient solutions found by NSGA-II have significantly lower token usage compared to the baseline (up to 27\% for \textsc{CREAK}). 
Except for \textsc{HotpotQA}, NSGA-II found a solution that significantly reduces token usage (between $5\%$ and $27\%$) without sacrificing accuracy. No solution significantly improves accuracy.
Overall, our findings suggest that search-based optimization has strong potential for designing agents that are both accurate and token-efficient.

\paragraph{Analysis of the found Solutions} We study common properties of the configurations returned by NSGA-II. The most accurate and most token-efficient configurations differ mainly in the maximum number of tool calls. For \textsc{gemma-4}, the most accurate configurations set it to 11.4 on average, whereas the most token-efficient ones set it to only 5.3. \textsc{gpt-oss} shows the same pattern, with 12.7 and 5.4, respectively. 

Moreover, the selected system prompts vary. Among the most token-efficient configurations, \textsc{gemma-4} uses the budget-aware system prompt (Option~4) in 55\% and \textsc{gpt-oss} even in 70\% of the runs. For its most accurate configurations, \textsc{gpt-oss} most frequently selects the prompt that enforces tool usage (Option~3). The most token-efficient configurations mostly use the \textsc{Wikipedia Lookup} modes \textit{next sentences} or \textit{keyword sentences} and set section headings for \textsc{Wikipedia Search} to \textit{off}. For the most accurate configurations, the \textit{full article} mode is used in $23\%$ of the cases.

\section{Conclusions, Limitations, and Future Work}\label{sec:conclusion}

This paper formulated context engineering for LLM-based agents as a multi-objective search problem. Using NSGA-II, we simultaneously optimized the system prompt, the tool-call budget, and the retrieval parameters of a Wikipedia-based agent with respect to accuracy and token usage. We performed experiments on four commonly used fact verification and question-answering benchmarks and two open-weight LLMs.
For each benchmark problem, we find a set of Pareto-optimal solutions with a trade-off between performance and token usage, allowing practitioners to explicitly select the configuration that fits best their cost and accuracy requirements. We observe that the found solutions often reduce token usage, while there are sometimes only minor gains in accuracy.
Additionally, we analyzed three Pareto-optimal solutions with different trade-offs on an unseen test set. In comparison to our baseline configuration, the most token-efficient configurations lead to a token reduction of up to $27\%$. For most problems, we even find a configuration that significantly lowers token usage without sacrificing accuracy. 
At the same time, providing more context significantly increased accuracy only for one problem, indicating that more retrieved information is not necessarily better. We further find that especially the number of agent tool calls and the system prompt influence the token usage. 
Overall, these findings suggest that an agent's context should be designed through systematic optimization rather than manual tuning, and that search-based methods are a promising tool for building agents that are both accurate and efficient. 

\paragraph{Limitations.}
The NSGA-II search is limited by the population size and the number of generations, and a more exhaustive search might find further improvements. However, our final experiments already used more than 2.8 billion tokens because we performed $5$ runs. For the same reason, we restricted the study to two LLMs and four benchmark problems. 
Furthermore, LLM outputs are not deterministic, and the Wikipedia tools retrieve information from current versions of the online pages, which limits the reproducibility of our experiments. We can also not rule out data leakage from the benchmark problems, however, using tools improved accuracy over the baseline without tools on all datasets, indicating that the agents do not rely solely on memorized knowledge.
Lastly, we used an LLM as a judge for the question-answering datasets. To mitigate this, we manually validated $100$ judge decisions and agreed with it in 97\% of cases.  

\paragraph{Future Work.}
Future work could consider other optimization objectives besides token usage and accuracy, such as runtime.
We also plan to enrich the search space, e.g., by letting an LLM evolve the system prompt instead of selecting among predefined ones, and by including context-management strategies such as summarizing or pruning the conversation history. 
Furthermore, we aim to extend the study to larger LLMs and to other agentic domains such as software engineering tasks, and to investigate whether optimized configurations transfer across datasets and models.

\bibliography{main}
\bibliographystyle{splncs04}

\end{document}